\documentclass[letterpaper, 10 pt, conference]{ieeeconf}

\IEEEoverridecommandlockouts
\usepackage{graphicx}
\usepackage{amsmath}
\usepackage{amssymb}
\usepackage{booktabs}
\usepackage{float}
\usepackage{xcolor}
\usepackage{verbatim}
\usepackage{array}
\usepackage{subcaption}
\definecolor{nominalblue}{RGB}{0,92,158}
\definecolor{residualorange}{RGB}{190,60,0}

\title{\LARGE \bf
Learning Cross-Semantic Force Residuals for Whole-Body Humanoid Manipulation
}

\author{Mengfan Liu, Dianyu Yin, Bi-Ke Zhu, Sichen Wu, Qian Sun, Weikai Qin, Hesheng Wang*%
\thanks{Mengfan Liu is with School of Automation and Intelligent Sensing, Shanghai Jiao Tong University, Shanghai, China, and also with Shanghai Innovation Institute, Shanghai, China.
        mengfan\_liu@sjtu.edu.cn}%
}

\begin{document}

\maketitle
\thispagestyle{empty}
\pagestyle{empty}

\begin{abstract}
Effective use of force feedback is essential for reliable
humanoid manipulation under uncertain interaction conditions.
However, existing methods often use raw force inputs or focus on force constraints,
but rarely extract task-agnostic, explicitly supervised force semantics.
To address this limitation, we propose SomaForce-Cross, a shared
force-adaptation framework that augments frozen controllers
with residual action corrections.
The framework fuses explicitly supervised direction and magnitude distributions from bilateral wrist force/torque histories via an outer product.
The resulting cross-semantic representation is then fused with action histories 
to produce action corrections across the arms, waist, and legs.
We evaluate the framework in simulation against the frozen scaffolds
on four source tasks under physical and sensing perturbations and
on two tasks excluded from residual training, deploying the same
residual policy without fine-tuning.
Compared with scaffold-only control, SomaForce-Cross improves mean
success by 3.52 percentage points on average over the source tasks and 17.97
percentage points on the unseen tasks. Beyond these success gains,
the learned policy exhibits posture adaptation, achieving greater task progress with lower contact forces on average.
\end{abstract}

\section{Introduction}
\label{sec:introduction}

\suppressfloats[t]
\begin{figure}[t]
    \centering
    \includegraphics[width=\columnwidth]{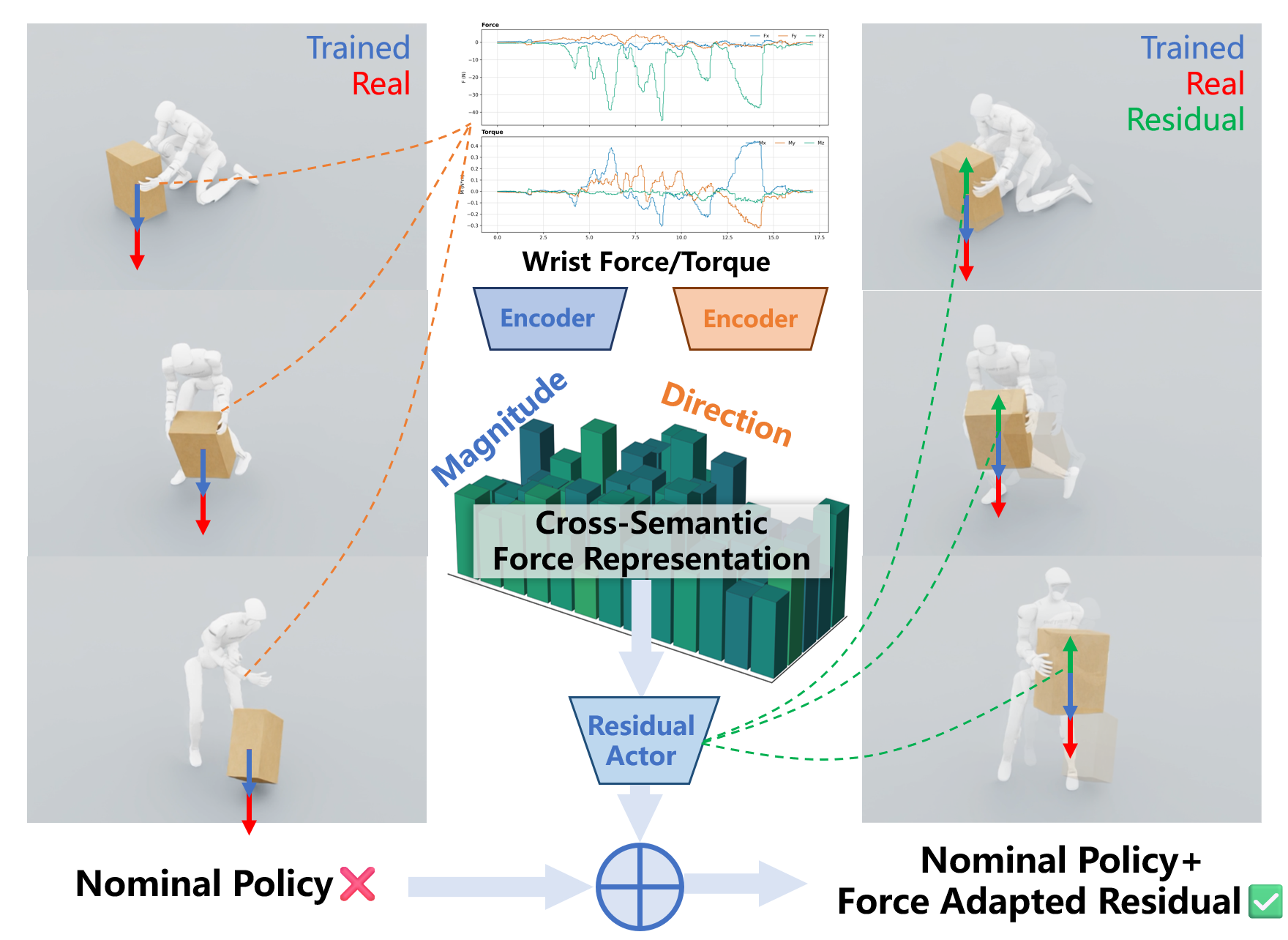}
    \caption{Overview of SomaForce-Cross. (Left) Under physical and sensing
mismatch, the frozen nominal policy deviates from its trained behavior
and fails to maintain stable contact. (Center) Bilateral wrist force/torque
histories are encoded into explicitly supervised direction and magnitude
distributions, whose outer product forms a cross-semantic force
representation that conditions a shared residual actor. (Right) The composed 
controller applies whole-body corrections over the arms,
waist, and legs, adapting interaction forces and posture to the
perturbed conditions and preserving task progress.}
    \label{fig:cover}
\end{figure}

Humanoid robots have developed rapidly in recent years and are
increasingly deployed in diverse contact-rich manipulation scenarios.
These tasks require not merely free-space motion tracking but sustained
contact, continuous regulation of interaction effort, and coordinated
whole-body motion. In realistic settings, interaction conditions,
including mechanism resistance, payload distribution, and sensing
uncertainty, may deviate substantially from policy training scenarios,
leading to task failure and whole-body instability. Execution-time
force adaptation is therefore essential for reliable contact-rich
manipulation under physical and sensing uncertainty.

Whole-body control, imitation learning, and reinforcement learning
have produced strong nominal priors for humanoid manipulation
\cite{murooka2025tact,falcon2025,ze2025twist}, and force-aware
policies demonstrate that force feedback can be exploited under
variations in load, friction, and contact dynamics
\cite{raibert1981hybrid,hogan1985impedance,forge2025,foar2025}.
Nevertheless, existing approaches typically treat force primarily as a
regulation target \cite{liu2025forcemimicforcecentricimitationlearning},
rely on task-dependent interaction directions \cite{anand2022evaluation}, or encode
force using raw and task-local representations \cite{Luo-RSS-21}. These
limitations hinder the development of a shared execution-time force
adaptation mechanism that extracts structured interaction information
from force feedback and refines whole-body actions across heterogeneous
manipulation tasks.

To address these limitations, we propose SomaForce-Cross, a shared
force-adaptation framework for whole-body humanoid manipulation.
SomaForce-Cross keeps task-specific whole-body controllers frozen and
learns a single residual policy that converts bilateral wrist force
feedback into whole-body action corrections, enabling transferable
force-aware adaptation across heterogeneous manipulation tasks while
preserving nominal task competence. Fig.~\ref{fig:cover} illustrates
the framework. Specifically, the main contributions are summarized as
follows:
\begin{itemize}
    \item \textbf{Unified bilateral force token.}
    A Unified Bilateral Wrist Token combines 6-axis force/torque,
    wrist motion, contact probabilities, and sensor-quality estimates,
    providing a fixed sensing interface across contact-rich tasks.

    \item \textbf{Task-agnostic force semantics.}
    Force observations are factorized into soft direction and
    magnitude semantics through explicitly supervised distributions,
    free of task-specific definitions.

    \item \textbf{Cross-semantic force representation.}
    The two semantic heads are explicitly coupled through an
    outer-product joint representation, forming a force latent that
    encodes which interaction direction is demanded at which force
    level.

    \item \textbf{Whole-body residual adaptation.}
    A shared residual network maps the learned force latent to
    whole-body corrections over the arms, waist, and legs, applied
    over frozen task policies while preserving the nominal task
    behavior.
\end{itemize}

The remainder of this paper is organized as follows.
Section~\ref{sec:related-work} reviews related work on whole-body
humanoid manipulation, force-aware representations, and adaptation to
uncertain interaction conditions. Section~\ref{sec:method} presents
the details of our method, Section~\ref{sec:experiments} reports the
experimental evaluation, Section~\ref{sec:ablation} presents ablation studies, and Section~\ref{sec:conclusion} concludes
the paper.

\section{Related Work}
\label{sec:related-work}

Reliable contact-rich humanoid manipulation requires coordinated whole-body
motion, informative use of force feedback, and adaptation to uncertain
interaction conditions. This section reviews related work from these three complementary perspectives.
\subsection{Coordinated Whole-Body Humanoid Manipulation}
\label{sec:rw-whole-body-humanoid}

Whole-body humanoid manipulation requires coordinated motion across multiple joints throughout the body
to manipulate objects while still maintaining stability.
TACT projects distributed tactile measurements into tactile tokens and fuses them with 
visual and joint-position tokens to predict future manipulation commands \cite{murooka2025tact}. 
FALCON trains force-adaptive loco-manipulation policies under external-force disturbances on the upper body.
Its upper- and lower-body agents are jointly trained with shared proprioception, 
allowing the lower body to adjust locomotion and posture when
external forces disturb the upper body \cite{falcon2025}.
Also, TWIST trains a unified whole-body controller through reinforcement learning
and behavior cloning to track retargeted human motions while maintaining
balance, enabling a real Unitree G1 to perform coordinated behaviors such as
lifting a box from the ground \cite{ze2025twist}. 
These systems offer complementary strategies for whole-body coordination.

\subsection{Force/Tactile-Aware Manipulation and Representation Learning}
\label{sec:rw-force-aware-policies}

Beyond coordinating whole-body motion, another central question is how force
information should be represented and incorporated into manipulation
policies. Some methods use control barrier functions to enforce predefined force or torque constraints by modifying robot commands when violating safety limit \cite{dawson2022barrierforce,wang2026guardingforce}.
In contrast to the hard constraints above, FORGE implements a soft force constraint by penalizing violations of a tunable force threshold in the training reward, which encourages the policy to adapt its actions 
to a desired range \cite{forge2025}.
However, they still fail to fully exploit interaction information contained in force feedback to improve action quality.  

Other works explicitly incorporate force or tactile
signals into the decision-making process. 
Tac-Man extracts normal and shear contact deformation from GelSight tactile
observations and uses them to correct the current pose online without knowing a predefined object kinematic model
\cite{tacman2024}. DoorBot uses thresholded joint-current and gripper-resistance feedback
as force and haptic cues to guide transitions among predefined motions during execution
\cite{doorbot2025}.
FoAR encodes force/torque history into temporal features,
fuses them with visual features and
conditions a diffusion policy to generate a sequence of actions \cite{foar2025}. 
However, each method develops its force-handling mechanism within a specific application domain,
such as assembly or articulated-object manipulation. FORGE also explicitly notes that the desired
force profile of a policy depends on the task at hand
\cite{forge2025}. Thus, these works do not provide an explicitly
supervised force representation that separates direction and magnitude
and can generalize across heterogeneous tasks.

\subsection{Adaptation to Uncertain Interaction Conditions}
\label{sec:rw-residual-adaptation}

Humanoid manipulation often faces challenges in real-world environments, 
where interaction conditions such as friction and contact stiffness 
may differ from the parameters assumed in the simulation environment during policy training.
To address this challenge, existing studies have explored several strategies. 

Dynamic Compliance Tuning adjusts controller parameters by modulating compliance gains during insertion to track desired contact forces \cite{zhang2024dynamic}. Rapid Motor Adaptation (RMA) uses predicted environment properties inferred 
by its trained adaptation module as additional inputs to the policy. 
RMA first trains the policy with a privileged environment embedding and then learns an adaptation module that predicts the same embedding from deployable observations, replacing the privileged input at inference time \cite{liang2024rma}.
Online Admittance Residual Learning applies residual adaptation to refine controller parameters through additional
corrections. It replays recent wrist-force measurements to adapt simulation-trained
admittance parameters \cite{zhang2023admittance}.
These approaches demonstrate that execution-time adaptation need not update network weights, and SomaForce-Cross connects these directions through a shared force-semantic representation and a single residual policy over frozen task-specific controllers.

\section{METHOD}
\label{sec:method}

\begin{figure*}[t]
    \centering
    \includegraphics[width=0.9\textwidth]{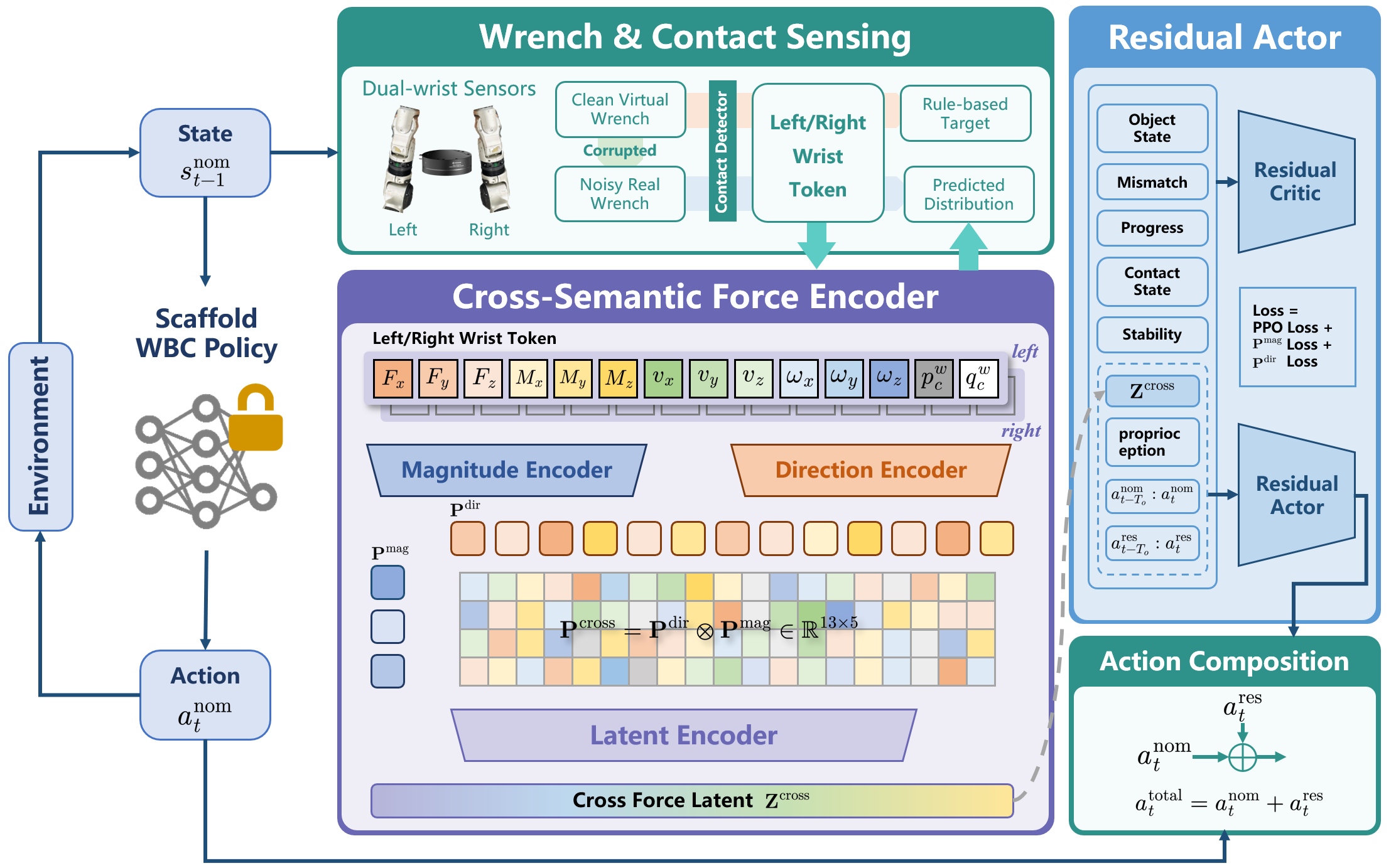}
    \caption{Overview of the SomaForce-Cross framework. A frozen whole-body
control (WBC) scaffold produces the nominal action from its own observation.
In parallel, bilateral wrist force/torque measurements are assembled into
wrist tokens together with contact probabilities and sensor-quality
estimates, encoded by a shared temporal encoder, and mapped to explicitly
supervised direction and magnitude distributions. Their outer product forms
a cross-semantic force table, which is compressed into a latent
$\boldsymbol{z}^{\mathrm{cross}}_t$ that conditions a shared residual actor
together with proprioception, nominal-action history, and the previous
executed action. The residual correction is added to the nominal action to
form the executed whole-body command. Solid arrows denote the online
execution loop; dashed branches are training-only: the clean simulator
wrench provides rule-based semantic targets to the two prediction heads, and
a privileged critic uses additional state features for value estimation.}
    \label{fig:method-overview}
\end{figure*}

SomaForce-Cross is a shared force-adaptation framework for whole-body humanoid manipulation.
We first retain the nominal controller as a prior.
Secondly, bilateral wrist force/torque signals arising from rigid-body interactions 
are assembled into wrist tokens. We encode these tokens into discrete semantic 
representations of direction and magnitude, which are subsequently combined into a cross-semantic distribution.
Finally, a shared residual actor predicts whole-body policy corrections based on the cross-semantic force latent. These corrections are combined with the nominal WBC policy to form the
force-adapted whole-body controller.

\subsection{Cross-Semantic Force Representation}
\label{sec:cross-representation}
Existing whole-body controllers already cover most nominal manipulation motions, making them an ideal interaction backbone for collecting contact force data and training the force adaptation network. We freeze a pretrained whole-body controller as our scaffold policy, which remains responsible for object-aware task progress and the broad whole-body motion. SomaForce-Cross then reacts to interaction evidence that the scaffold fails to anticipate, allowing it to focus purely on force adaptation instead of relearning complete behaviors such as door opening, pushing, or transport.

\subsubsection{Unified Bilateral Wrist Token}
The sensing stream in Fig.~\ref{fig:method-overview} starts from the simulated
rigid-body interaction. After each physics step,
the incoming joint wrench at each wrist is transformed to the force/torque
sensor frame and expressed in the gravity-aligned robot-base-yaw frame. They are written as
\begin{equation}
    \boldsymbol{w}^{\mathrm{clean}}_{t,w}=\begin{bmatrix}
    \boldsymbol{F}^{\mathrm{clean}}_{t,w}\\
    \boldsymbol{M}^{\mathrm{clean}}_{t,w}\end{bmatrix}\in\mathbb{R}^{6},
    \quad w\in\{L,R\}.
    \label{eq:clean-wrench-new}
\end{equation}
where $\boldsymbol{w}^{\mathrm{clean}}_{t,w}$ denotes the clean 6-axis wrist wrench, $t$ is the time step, $w \in \{L,R\}$ indexes the left and right wrist, and $\boldsymbol{F}^{\mathrm{clean}}_{t,w}$ and $\boldsymbol{M}^{\mathrm{clean}}_{t,w}$ are the corresponding 3-axis force and torque measurements expressed in the gravity-aligned robot-base-yaw frame.

This clean wrench contains the reaction generated by the current contact and
is available only inside the simulator. We do not provide it
directly to the policy. Instead, a virtual sensor corrupts it so that training
observations resemble a real wrist F/T sensor with imperfect calibration and
timing.
The corruption reduces the sim2real
observation gap. The clean signal remains restricted to the training target
branch.

For wrist $w\in\{L,R\}$, we form the deployable token
\begin{equation}
    \boldsymbol{s}_{t,w}=\operatorname{concat}\!\left(
      \frac{\boldsymbol{F}^{\mathrm{obs}}_{t,w}}{F_s},
      \frac{\boldsymbol{M}^{\mathrm{obs}}_{t,w}}{M_s},
      \boldsymbol{v}_{t,w},\hat p^c_{t,w},\eta_{t,w}\right)\in\mathbb{R}^{14},
    \label{eq:wrist-token-new}
\end{equation}
where $\boldsymbol{F}^{\mathrm{obs}}_{t,w}$ and $\boldsymbol{M}^{\mathrm{obs}}_{t,w}$ are the corrupted (observed) force and torque of wrist $w$, $F_s$ and $M_s$ are their scaling factors for normalization,  $\boldsymbol{v}_{t,w}\in\mathbb{R}^{6}$ is the wrist twist,
$\hat p^c_{t,w}$ is the observed contact probability, and $\eta_{t,w}$ is a
sensor-quality estimate. 

We use $F_s=100$ N and $M_s=10$ N$\cdot$m and retain
the causal window as
\begin{equation}
    \boldsymbol{W}_{t,w}=[\boldsymbol{s}_{t-15,w},\ldots,\boldsymbol{s}_{t,w}]\in
    \mathbb{R}^{16\times14},
    \label{eq:wrist-history-new}
\end{equation}
where $\boldsymbol{W}_{t,w}\in\mathbb{R}^{16\times14}$ stacks the most recent 16 tokens, covering a 0.4 s causal window at 50 Hz.

The token combines force, motion, contact, and quality in one fixed interface.
 The temporal window lets the encoder distinguish contact onset,
sustained resistance, and recovery instead of reacting to one noisy sample.
Both wrist histories are passed through the shared causal TCN. 
Each encoded
feature is augmented with an 8-dimensional learned side embedding
$\boldsymbol{b}_w$ to preserve left-right identity. The two augmented
features are then concatenated to form the bilateral representation given by
\begin{equation}
    \begin{aligned}
    \boldsymbol{h}_{t,w}
    &= \operatorname{Pool}
    (\operatorname{TCN}_{\phi}(\boldsymbol{W}_{t,w})),\\
    \boldsymbol{e}_t
    &= \mathop{\operatorname{concat}}_{w\in\{L,R\}}
    [\boldsymbol{h}_{t,w},\boldsymbol{b}_w]
    \in\mathbb{R}^{272}.
    \end{aligned}
    \label{eq:wrist-encoder-new}
\end{equation}
where $\boldsymbol{h}_{t,w}$ is the pooled feature of wrist $w\in\{L,R\}$, $\operatorname{TCN}_{\phi}$ denotes the shared temporal encoder with parameters $\phi$, and $\boldsymbol{b}_w$ is the learnable side embedding. The fused feature $\boldsymbol{e}_t$ is then passed to the direction and magnitude encoders.

\subsubsection{Cross-Semantic Force Encoder}
The fused feature from the bilateral encoder is mapped to two semantic heads,
which produce the direction and magnitude probability distributions given by
\begin{equation}
    \begin{aligned}
    \boldsymbol{p}^{\mathrm{dir}}_t&=\operatorname{softmax}
    (g^{\mathrm{dir}}_{\phi}(\boldsymbol{e}_t))\in\Delta^{13},\\
    \boldsymbol{p}^{\mathrm{mag}}_t&=\operatorname{softmax}
    (g^{\mathrm{mag}}_{\phi}(\boldsymbol{e}_t))\in\Delta^{5}.
    \end{aligned}
    \label{eq:semantic-heads-new}
\end{equation}
where $\boldsymbol{p}^{\mathrm{dir}}_t\in\Delta^{13}$ and $\boldsymbol{p}^{\mathrm{mag}}_t\in\Delta^{5}$ are the predicted direction and magnitude distributions at time step $t$, and $g^{\mathrm{dir}}_{\phi}$, $g^{\mathrm{mag}}_{\phi}$ are the two semantic heads that map the fused bilateral feature $\boldsymbol{e}_t$ to logits, followed by softmax normalization. The two heads share the encoder parameters $\phi$ while specializing in different semantic aspects of the contact force.

Table~\ref{tab:semantic-vocab} defines the vocabulary used by the two heads.
The
direction head identifies the signed axis on which the interaction is
concentrated, while the magnitude head identifies its demand level. We use distributions rather than hard decisions because the
same force direction can be benign at low demand and destabilizing at high
demand, especially around contact transitions.

\begin{table}[t]
    \caption{Force-semantic vocabulary used by the two prediction heads.}
    \label{tab:semantic-vocab}
    \centering
    \footnotesize
    \setlength{\tabcolsep}{3pt}
    \begin{tabular*}{\columnwidth}
        {@{\extracolsep{\fill}}p{0.20\columnwidth}p{0.72\columnwidth}@{}}
        \toprule
        \multicolumn{1}{c}{Head} &
        \multicolumn{1}{c}{Semantic states and interpretation} \\
        \midrule
        Direction
        & $+F_x,-F_x,+F_y,-F_y,+F_z,-F_z,$
          $+M_x,-M_x,+M_y,-M_y,+M_z,-M_z,$ neutral/mixed. \\
        Magnitude
        & release/none, low, moderate, high, critical/recover \\
        \bottomrule
    \end{tabular*}
\end{table}

The Cross-Semantic Force Encoder in Fig.~\ref{fig:method-overview}
represents direction-magnitude coupling through the outer product of
the two predicted distributions rather than their concatenation.
The resulting cross-semantic representation is 
\begin{equation}
    \begin{aligned}
    \boldsymbol{p}^{\mathrm{dir}}_t
    &\in\Delta^{13},\quad
    \boldsymbol{p}^{\mathrm{mag}}_t\in\Delta^{5},\\
    \boldsymbol{P}^{\mathrm{cross}}_t(i,j)
    &= p^{\mathrm{dir}}_{t,i}p^{\mathrm{mag}}_{t,j},\\
    \boldsymbol{z}^{\mathrm{cross}}_t
    &= E_{\mathrm{cross},\phi}
    (\operatorname{vec}(\boldsymbol{P}^{\mathrm{cross}}_t))
    \in\mathbb{R}^{64},
    \end{aligned}
    \label{eq:cross-semantics-new}
\end{equation}
where $\boldsymbol{P}^{\mathrm{cross}}_t\in\mathbb{R}^{13\times5}$
is a joint semantic table whose entries correspond to specific
combinations of direction and force-demand level. 
The table is flattened into a 65-dimensional
vector and passed through a $65\!\rightarrow\!128\!\rightarrow\!64$
MLP to obtain $\boldsymbol{z}^{\mathrm{cross}}_t$. The resulting
latent representation conveys the joint force semantics to the
residual actor, which uses it to generate a force-adaptive
residual action.

\subsubsection{Semantic Supervision}
We normalize the clean simulator wrench by $F_s$ and $M_s$, convert its signed axis dominance into a soft direction target, and map its combined F/T strength onto five Gaussian bins centered at $\{0, 0.25, 0.5, 0.75, 1\}$ with $\sigma = 0.15$. For a contact-weighted target pair $(\boldsymbol{y}^{\mathrm{dir}}_t, \boldsymbol{y}^{\mathrm{mag}}_t)$, the semantic loss is
\begin{equation}
    \mathcal{L}_{\mathrm{sem}}=
    \frac{\sum_t\omega_t\left[
    D_{\mathrm{KL}}(\boldsymbol{y}^{\mathrm{dir}}_t\|\boldsymbol{p}^{\mathrm{dir}}_t)
    +D_{\mathrm{KL}}(\boldsymbol{y}^{\mathrm{mag}}_t\|\boldsymbol{p}^{\mathrm{mag}}_t)
    \right]}{\max(\sum_t\omega_t,1)},
    \label{eq:semantic-loss-new}
\end{equation}
where $\boldsymbol{y}^{\mathrm{dir}}_t$ and $\boldsymbol{y}^{\mathrm{mag}}_t$ are the soft direction and magnitude targets derived from the clean wrench, $\boldsymbol{p}^{\mathrm{dir}}_t$ and $\boldsymbol{p}^{\mathrm{mag}}_t$ are the predicted distributions from Eq.~(\ref{eq:semantic-heads-new}), and $\omega_t$ is the probability that at least one wrist is in contact, preventing the non-contact stage from dominating the loss. 

This rule-based supervision is used because the clean wrench is available in simulation while semantic labels are not. It anchors the latent to physically interpretable quantities without requiring a separate force teacher. The wrist encoder, the two semantic heads, the cross encoder, and the residual actor are optimized jointly with a single Adam update. Consequently, the PPO objective propagates gradients through $\boldsymbol{z}^{\mathrm{cross}}_t$ from the task return, while $\mathcal{L}_{\mathrm{sem}}$ directly shapes the direction and magnitude heads. No separate optimizer, pretraining stage, or privileged force input is needed for the cross encoder.

\subsection{Residual Policy Training and Execution}
\label{sec:residual-control}

\subsubsection{Residual Actor and Critic Architectures}

The residual actor receives the four online streams shown in the Residual
Actor block
of Fig.~\ref{fig:method-overview}, including the cross-semantic latent, proprioception,
the recent nominal-action history, and the previous executed action. The residual actor's observation vector is given by
\begin{equation}
\boldsymbol{o}^{\mathrm{res}}_t=\operatorname{concat}\!\left(
\boldsymbol{z}^{\mathrm{cross}}_t,\boldsymbol{p}^{\mathrm{prop}}_t,
\boldsymbol{A}^{\mathrm{nom}}_t,\boldsymbol{a}_{t-1}\right)\in\mathbb{R}^{220}.
\label{eq:residual-policy-input-new}
\end{equation}
where $\boldsymbol{p}^{\mathrm{prop}}_t\in\mathbb{R}^{64}$,
$\boldsymbol{A}^{\mathrm{nom}}_t\in\mathbb{R}^{23\times3}$, and
$\boldsymbol{a}_{t-1}\in\mathbb{R}^{23}$.
The nominal history indicates the scaffold's
current intent, while the previous action records the effect of earlier
adaptation. This lets one shared actor coordinate arms, waist, and legs.

The privileged critic receives the 668-dimensional policy observation together
with object, mismatch, progress, contact, and stability features. These
additional state variables expose hidden physical conditions during training,
reducing value-estimation variance while leaving the actor deployable.
The critic is shared across tasks and is used only for value estimation. Its
privileged inputs are not passed to the residual actor.


\subsubsection{Joint Reward and Optimization Objective}

The residual is not rewarded for changing the action by itself. Each task keeps
its own progress and terminal terms, while the shared reward discourages force
waste, unexpected contact, abrupt residual changes, and loss of stability. 
The force term uses the normalized wrist wrench and penalizes force above the
expected-contact threshold. The contact term rewards contact where the task
expects it and penalizes unexpected contact. The residual magnitude and residual rate terms penalize large or abrupt
corrections, so the policy is discouraged from deviating from the nominal
action beyond what the task return justifies. Stability and terminal terms handle support-margin violations, success,
failure, and invalid simulation states.

\begin{table}[t]
    \caption{Reward functions used for residual-policy training.}
    \label{tab:reward-functions}
    \centering
    \footnotesize
    \setlength{\tabcolsep}{3pt}
    \begin{tabular*}{\columnwidth}{@{\extracolsep{\fill}}lrlr@{}}
        \toprule
        \multicolumn{2}{c}{Task and interaction} &
        \multicolumn{2}{c}{Regularization and safety} \\
        \midrule
        Reward & Weight & Reward & Weight \\
        \midrule
        Progress & $5.00$ & Force penalty & $0.50$ \\
        Contact alignment & $1.00$ & Stability penalty & $1.00$ \\
        Terminal success & $5.00$ & Residual magnitude & $0.05$ \\
        Terminal failure & $-10.00$ & Residual rate & $0.02$ \\
        Non-finite state & $-20.00$ & & \\
        \bottomrule
    \end{tabular*}
\end{table}

We optimize the shared policy with clipped PPO and train the semantic heads at
the same time. With importance ratio $\rho_t$ and advantage estimate $\hat A_t$,
the policy term is
\begin{equation}
\begin{aligned}
\mathcal{L}_{\mathrm{PPO}}={}&-\mathbb{E}_t\!\left[\min\!\left(
\rho_t\hat A_t,\operatorname{clip}(\rho_t,1-\epsilon,1+\epsilon)\hat A_t
\right)\right]\\
&+c_v\mathcal{L}_V-c_H\mathcal{H}.
\end{aligned}
\label{eq:ppo-loss-new}
\end{equation}

The contact-weighted direction and magnitude losses from
\eqref{eq:semantic-loss-new} are added to this term, which are expressed as
\begin{equation}
    \mathcal{L}_{\mathrm{total}}=\mathcal{L}_{\mathrm{PPO}}
    {}+0.05\,\mathcal{L}_{\mathrm{sem}} .
    \label{eq:total-training-loss-new}
\end{equation}

There is no independent target for the cross matrix: control gradients and the
two supervised marginals jointly shape its latent. This avoids introducing a
second force teacher or a separate distillation stage. The corresponding
optimizer and PPO hyperparameters are reported in the Appendix.


\section{EXPERIMENTS}
\label{sec:experiments}

\subsection{Experiment Setup}
We adopt HDMI~\cite{weng2025hdmilearninginteractivehumanoid} to train four nominal motion-tracking controllers covering door opening, box pushing, suitcase transport, and large-box transport. These controllers are frozen and serve as the nominal scaffolds throughout residual-policy training.
Table~\ref{tab:source-tasks} summarizes the reference motions used for each task.

\begin{table}[H]
    \caption{Task reference motion \& motion horizon.}
    \label{tab:source-tasks}
    \centering
    \footnotesize
    \setlength{\tabcolsep}{6pt}
    \begin{tabular*}{\columnwidth}{
        @{\hspace{0.10\columnwidth}\extracolsep{\fill}}
        lc
        @{\hspace{0.10\columnwidth}}
    }
        \toprule
        \multicolumn{1}{@{\hspace{0.06\columnwidth}}c}{Reference motion}
        & Horizon (frames) \\
        \midrule
        push\_door\_hand & 508 \\
        push\_box & 792 \\
        sub1\_suitcase\_011 & 472 \\
        sub10\_largebox\_014 & 199 \\
        \bottomrule
    \end{tabular*}
\end{table}

\begin{table*}[t]
    \caption{Performance of the frozen scaffold and SomaForce-Cross on source and held-out tasks.}
    \label{tab:seen-unseen-results}
    \centering
    \footnotesize
    \setlength{\tabcolsep}{4pt}
    \begin{tabular*}{\textwidth}{@{\extracolsep{\fill}}llccccc@{}}
        \toprule
        Split & Task & Success Rate (\%) $\uparrow$
        & Final Progress $\uparrow$ & $F_{\mathrm{p95}}$ (N) $\downarrow$
        & Contact Duration (\%) $\downarrow$ & Compliance $R^2$ $\uparrow$ \\
        \midrule
        Seen & Door opening
        & \textbf{100.00} $\rightarrow$ \textbf{100.00}
        & \textbf{1.74} $\rightarrow$ \textbf{1.74}
        & 21.60 $\rightarrow$ \textbf{21.36}
        & 6.75 $\rightarrow$ \textbf{6.46}
        & \textbf{0.97} $\rightarrow$ \textbf{0.97} \\
        & Push box
        & 85.16 $\rightarrow$ \textbf{93.75}
        & 1.01 $\rightarrow$ \textbf{1.04}
        & 45.23 $\rightarrow$ \textbf{39.71}
        & 74.59 $\rightarrow$ \textbf{66.11}
        & \textbf{0.98} $\rightarrow$ \textbf{0.98} \\
        & Suitcase
        & 83.20 $\rightarrow$ \textbf{88.28}
        & 0.91 $\rightarrow$ \textbf{0.92}
        & 60.98 $\rightarrow$ \textbf{60.19}
        & 37.09 $\rightarrow$ \textbf{36.59}
        & \textbf{1.00} $\rightarrow$ \textbf{1.00} \\
        & Large box
        & 96.48 $\rightarrow$ \textbf{96.88}
        & \textbf{0.97} $\rightarrow$ \textbf{0.97}
        & 71.89 $\rightarrow$ \textbf{68.49}
        & \textbf{59.06} $\rightarrow$ 59.36
        & \textbf{0.96} $\rightarrow$ 0.87 \\
        & Macro average
        & 91.21 $\rightarrow$ \textbf{94.73}
        & 1.16 $\rightarrow$ \textbf{1.17}
        & 49.93 $\rightarrow$ \textbf{47.44}
        & 44.37 $\rightarrow$ \textbf{42.13}
        & \textbf{0.98} $\rightarrow$ 0.95 \\
        \midrule
        Unseen & Stool climb
        & 36.72 $\rightarrow$ \textbf{71.88}
        & 0.90 $\rightarrow$ \textbf{0.93}
        & 49.14 $\rightarrow$ \textbf{48.76}
        & 38.89 $\rightarrow$ \textbf{34.30}
        & \textbf{1.00} $\rightarrow$ \textbf{1.00} \\
        & Board topple-and-cross
        & 35.16 $\rightarrow$ \textbf{35.94}
        & 0.53 $\rightarrow$ \textbf{0.54}
        & 25.55 $\rightarrow$ \textbf{23.89}
        & \textbf{8.68} $\rightarrow$ 8.89
        & \textbf{1.00} $\rightarrow$ \textbf{1.00} \\
        & Macro average
        & 35.94 $\rightarrow$ \textbf{53.91}
        & 0.72 $\rightarrow$ \textbf{0.73}
        & 37.34 $\rightarrow$ \textbf{36.32}
        & 23.78 $\rightarrow$ \textbf{21.60}
        & \textbf{1.00} $\rightarrow$ \textbf{1.00} \\
        \bottomrule
    \end{tabular*}
\end{table*}

All experiments are conducted on four NVIDIA GeForce RTX~4090 GPUs with an Intel Xeon Gold~6530 CPU. The software stack comprises Ubuntu~22.04, Python~3.11, PyTorch~2.7 with CUDA~12.8, Isaac Sim~5.1, Isaac Lab~0.47.2, and RSL-RL~3.0.1. Physics is simulated at 200~Hz and policy actions are applied at 50~Hz. Training uses 256 parallel environments distributed evenly across the four GPUs, with a total budget of 2442 iterations corresponding to 20{,}004{,}864 environment transitions. Checkpoints and periodic evaluations are recorded every 250{,}000 logical transitions, and the accumulated training time is approximately 3.1~h. Full optimization and update settings are provided in the Appendix.

We additionally evaluate under perturbed conditions that sample the physical and sensing variations covered by the training curriculum, including door mechanics, object masses, object and stance poses, and wrist F/T bias, noise, delay, and saturation. The exact ranges are listed in the Appendix.
For the evaluation protocol and metrics, we compare each frozen scaffold with its residual-augmented
policy under identical evaluation conditions. For each source task,
we evaluate 256 paired episodes under the perturbed condition and 128 paired
episodes under the nominal condition. Success Rate is computed over all
evaluation episodes.
Besides Success Rate, we report four secondary metrics:
\begin{enumerate}
    \setlength{\itemsep}{2pt}
    \setlength{\parskip}{0pt}
    \setlength{\parsep}{0pt}
    \item Final Progress ($\uparrow$):
    The mean normalized task progress at the end of an episode. Higher values
    indicate greater terminal task advancement.
    \item \boldmath$F_{\mathrm{p95}}$ ($\downarrow$):
    The 95th percentile of the contact-force magnitude in newtons. Lower
    values indicate fewer extreme-force events and gentler physical
    interaction.
    \item Contact Duration ($\downarrow$):
    The mean fraction of an episode during which both wrists remain in
    contact. Lower values indicate more efficient force usage in completing the task.
    \item Compliance $R^2$ ($\uparrow$):
    The coefficient of determination between the virtually observed and clean
    simulated wrist F/T components over contact samples. Higher values indicate
    closer wrench agreement.
\end{enumerate}

\subsection{Main Results on Source Tasks}

Table~\ref{tab:seen-unseen-results} shows that SomaForce-Cross increases the macro Success Rate under perturbations from 91.21\% to 94.73\%, a gain of 3.52 percentage points. Success Rate improves by 8.59 points in box pushing, 5.08 points in suitcase transport, and 0.40 points in large-box transport, while door opening remains saturated at 100\%. The largest gain appears in box pushing, where sustained contact also drops from 74.59\% to 66.11\%, indicating more efficient force usage. Final Progress increases from 1.16 to 1.17, and macro \(F_{\mathrm{p95}}\) decreases from 49.93~N to 47.44~N, showing greater task advancement together with fewer high-force events. Under nominal conditions, the scaffold and SomaForce-Cross achieve macro Success Rates of 99.61\% and 100.00\%, respectively, confirming that the residual preserves nominal task competence.

\subsection{Force-Progress Analysis}

\begin{figure}[t]
    \centering
    \includegraphics[width=\columnwidth]{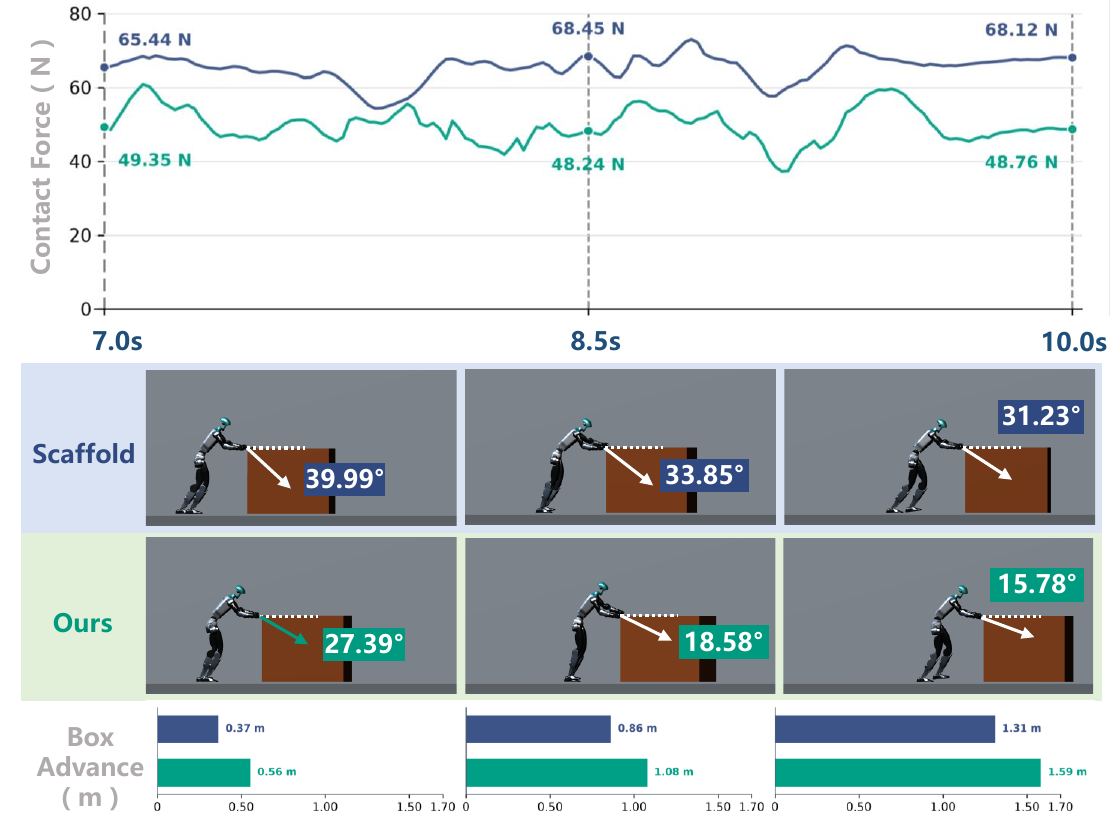}
    \caption{Time-aligned force and progress comparison on box pushing. The top
    panel shows contact-force trajectories for the frozen scaffold (blue) and
    SomaForce-Cross (green). The middle panels compare whole-body configurations
    and the annotated interaction-force angle relative to the horizontal at
    $7.0$, $8.5$, and $10.0$~s. The bottom panels report cumulative box advance
    at the same timestamps. SomaForce-Cross adopts a learned strategy of applying force more horizontally, advancing the box farther with lower contact force.}
    \label{fig:box-force-progress}
\end{figure}

Figure~\ref{fig:box-force-progress} examines a representative box-pushing
rollout at three aligned timestamps. SomaForce-Cross maintains lower contact
force than the frozen scaffold throughout the displayed interval. At
$t=10.0$~s, for example, the contact force is $48.76$~N rather than
$68.12$~N, while the box has advanced $1.59$~m rather than $1.31$~m. The same
co-improvement is visible at $7.0$~s and $8.5$~s. The annotated interaction-force
angle relative to the horizontal also decreases from $39.99^{\circ}$,
$33.85^{\circ}$, and $31.23^{\circ}$ for the scaffold to $27.39^{\circ}$,
$18.58^{\circ}$, and $15.78^{\circ}$ with SomaForce-Cross. Together, these
time-aligned observations show that the residual changes the whole-body
interaction strategy to produce greater task progress without relying on
larger contact forces.

\subsection{Zero-Shot Transfer to Unseen Tasks}
We next evaluate task-level zero-shot transfer on \emph{move\_stool-climb} and \emph{topple\_wood\_board\_and\_cross}. Neither task nor its interaction objective participates in residual-policy training. Each unseen task uses a fixed task-specific HDMI teacher, while the same residual policy trained jointly on the four source tasks is deployed without fine-tuning or parameter updates.

As shown in Table~\ref{tab:seen-unseen-results}, SomaForce-Cross improves Success Rate by 35.16 and 0.78 percentage points on the two tasks, respectively, while reducing \(F_{\mathrm{p95}}\) on both and sustained contact on stool climbing (38.89\% \(\rightarrow\) 34.30\%). These results demonstrate zero-shot generalization beyond the four training tasks, with particularly strong transfer to stool climbing. The smaller gain on board topple-and-cross suggests that this task remains limited by the scaffold's nominal motion rather than force adaptation.

\section{ABLATIONS}
\label{sec:ablation}

\begin{figure*}[t]
    \centering
    \begin{subfigure}{\textwidth}
        \centering
        \includegraphics[width=\textwidth]{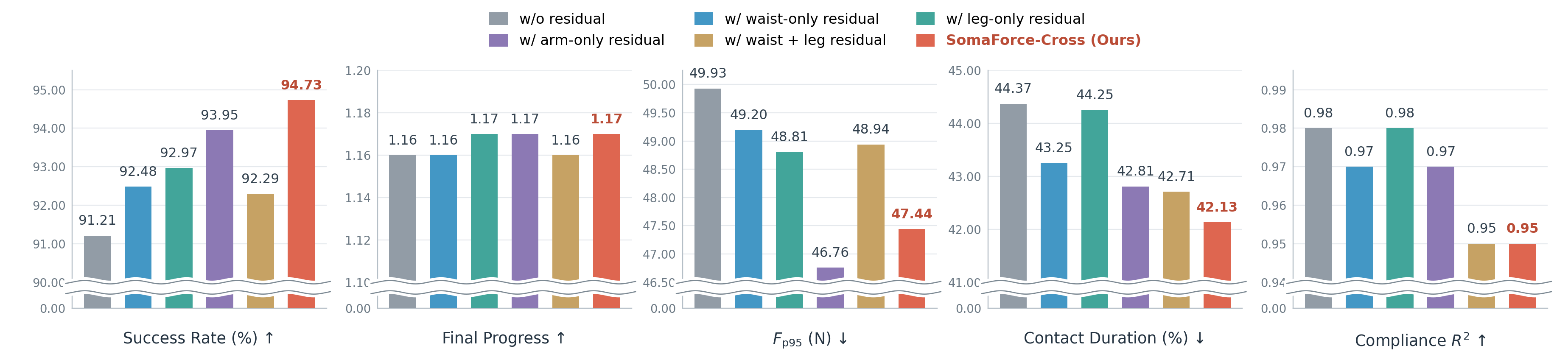}
        \caption{The R ablation}
        \label{fig:r-ablation}
    \end{subfigure}

    \begin{subfigure}{\textwidth}
        \centering
        \includegraphics[width=\textwidth]{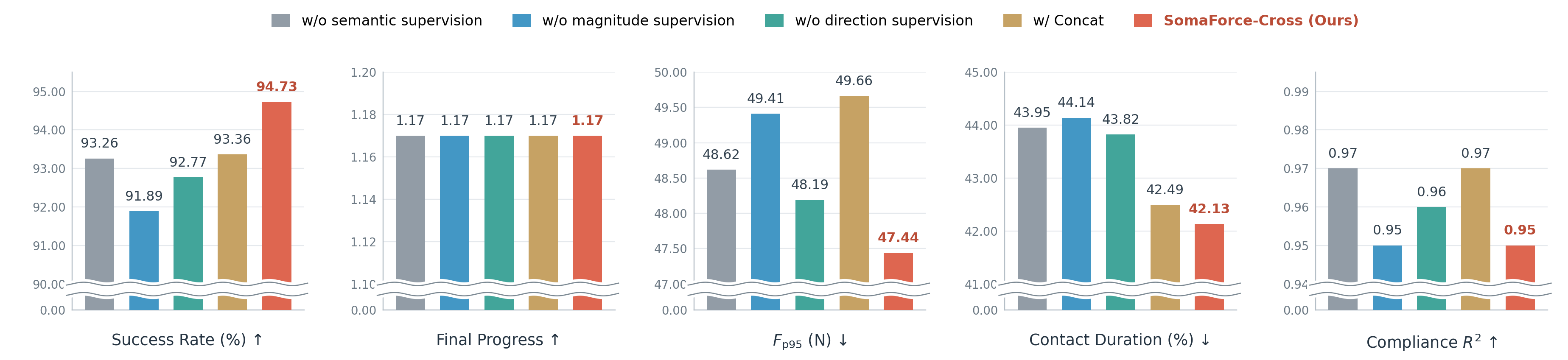}
        \caption{The S ablation}
        \label{fig:s-ablation}
    \end{subfigure}
    \caption{Ablation studies on residual scope and semantic supervision/fusion. 
    (a) is residual joint-scope ablation. Each panel reports one metric over
        the four source tasks. Colors identify the six residual scopes.
        Arrows indicate the preferred metric direction.
    (b) is semantic-supervision and fusion ablation. The five variants
        progressively add direction supervision, magnitude supervision, and either
        concatenation or outer-product fusion.}
    \label{fig:ablation}
\end{figure*}

For every residual-scope and semantic-supervision variant, we evaluate 60
checkpoint segments and select the segment with the highest Success Rate under
the fixed perturbed-condition evaluation protocol. All results are macro
averages over the four source tasks. Variants are identified by color in each panel of Fig.~\ref{fig:ablation}.

\subsection{Residual Joint Scope}
The R ablation varies the joints that receive residual corrections while
keeping the force encoder and training protocol fixed.
Figure~\ref{fig:r-ablation} shows that the full-body variant achieves the
highest Success Rate ($94.73\%$) and the second-lowest $F_{\mathrm{p95}}$
($47.44$~N), which is only $0.68$~N higher than the arm-only variant.
This small gap indicates that the arm-only residual adopts a more
force-conservative strategy, whereas full-body corrections exploit waist and
leg authority to sustain task progress under perturbations at the cost of
marginally higher peak force. 
Restricting the residual to the waist or legs provides smaller gains over the
scaffold, whereas combining these groups without arm corrections does not match
the full-body variant. The full-body policy also reduces Contact Duration
from $44.37\%$ to $42.13\%$, indicating less sustained two-wrist contact, while
reaching the highest Final Progress value of $1.17$. Its Compliance $R^2$
remains $0.95$, so the gain does not result from an increase in sensor
reconstruction agreement. Overall, the full-body variant attains the best
balance between task completion and interaction quality.

\subsection{Semantic Supervision and Fusion}
The S ablation isolates the two semantic losses and compares concatenation with
the proposed outer-product fusion.
As shown in Fig.~\ref{fig:s-ablation}, the full model obtains the highest
Success Rate ($94.73\%$), the lowest $F_{\mathrm{p95}}$ ($47.44$~N), and the
lowest Contact Duration ($42.13\%$). Using only direction supervision lowers
Success Rate to $91.89\%$, while using only magnitude supervision reaches
$92.77\%$. Replacing the outer product with concatenation gives $93.36\%$
Success Rate but the highest $F_{\mathrm{p95}}$ ($49.66$~N), indicating that
the explicit direction-magnitude interaction is important for both
effectiveness and force economy. Final Progress is $1.17$ for all variants, so
the main differences appear in task completion and interaction quality.

\section{CONCLUSION}
\label{sec:conclusion}

SomaForce-Cross addresses execution-time force adaptation for contact-rich
whole-body humanoid manipulation under physical uncertainty. The
method keeps existing whole-body controllers frozen and learns a shared
residual policy from bilateral wrist force/torque information. Explicit
supervision separates interaction direction and magnitude, while their
outer-product fusion forms a joint semantic representation of contact force. Conditioned
on this representation, the residual policy produces corrections over the arms, waist, and legs,
allowing the robot to adapt the nominal behavior without relearning the
complete task motion.

In experiments, SomaForce-Cross improves the overall Success Rate on the four trained tasks under perturbed conditions while reducing peak contact force and improving contact efficiency. Without any fine-tuning, the same residual policy also improves success on unseen contact tasks. These
results not only indicate that SomaForce-Cross acquires the ability to perceive interaction state and adjust whole-body behavior, but also support shared force semantics as a practical interface between
contact sensing and whole-body action adaptation. 

Despite these results, SomaForce-Cross has several limitations.
First, the rule-based semantic targets rely on the signed-axis dominance
of the clean wrench, which can be ambiguous during multi-contact or
low-force transitions; deriving supervision directly from interaction
outcomes is an appealing alternative.
Second, zero-shot transfer is bounded by the quality of the frozen
scaffold: when the nominal motion itself is the bottleneck, as in board
topple-and-cross, force adaptation alone yields limited gains.
Finally, we consider wrist force/torque sensing only; extending the
shared semantics to tactile arrays or vision-based contact estimation
remains future work.

\appendix[Training and Implementation Details]

\subsection{Optimization Configuration}
Table~\ref{tab:appendix-optimization} reports the update and optimization
settings omitted from the main experimental protocol.

\begin{table}[H]
    \caption{Optimization and update configuration.}
    \label{tab:appendix-optimization}
    \centering
    \footnotesize
    \setlength{\tabcolsep}{5pt}
    \begin{tabular*}{\columnwidth}{
        @{\hspace{0.06\columnwidth}\extracolsep{\fill}}
        lc
        @{\hspace{0.06\columnwidth}}
    }
        \toprule
        \multicolumn{1}{@{\hspace{0.12\columnwidth}}c}{Setting}
        & Value \\
        \midrule
        Optimizer & Adam \\
        Learning rate & $3\times10^{-4}$ \\
        PPO clipping ratio & $0.2$ \\
        Discount factor $\gamma$ & $0.99$ \\
        GAE parameter $\lambda$ & $0.95$ \\
        Value-loss coefficient & $1.0$ \\
        Entropy coefficient & $10^{-3}$ \\
        Maximum gradient norm & $1.0$ \\
        Rollout length per environment & 32 steps \\
        Transitions per global rollout & 8192 \\
        Optimization epochs per update & 3 \\
        Minibatches per update & 8 \\
        \bottomrule
    \end{tabular*}
\end{table}

\subsection{Perturbation Configuration}
Table~\ref{tab:appendix-perturbations} lists the physical and sensing
perturbation ranges used in the experiments. Object- and stance-pose
perturbations and the wrist F/T corruption model use task-specific settings.

\begin{table}[H]
    \caption{Physical and sensing perturbation ranges.}
    \label{tab:appendix-perturbations}
    \centering
    \footnotesize
    \setlength{\tabcolsep}{5pt}
    \begin{tabular*}{\columnwidth}{
        @{\hspace{0.06\columnwidth}\extracolsep{\fill}}
        lc
        @{\hspace{0.06\columnwidth}}
    }
        \toprule
        \multicolumn{1}{@{\hspace{0.06\columnwidth}}c}{Perturbed quantity}
        & Range or setting \\
        \midrule
        Door friction & $[0.2,3.0]$ \\
        Door damping & $[0.4,4.0]$ \\
        Box mass & $[3,13]$~kg \\
        Suitcase mass & $[0.75,3.0]$~kg \\
        Large-box mass & $[0.7,1.4]$~kg \\
        Object and stance poses & Task-specific perturbations \\
        Wrist F/T sensing & Bias, noise, delay, saturation \\
        \bottomrule
    \end{tabular*}
\end{table}


\bibliographystyle{IEEEtran}
\bibliography{IEEEabrv,references}

@ARTICLE{murooka2025tact,
  author={Murooka, Masaki and Hoshi, Takahiro and Fukumitsu, Kensuke and Masuda, Shimpei and Hamze, Marwan and Sasaki, Tomoya and Morisawa, Mitsuharu and Yoshida, Eiichi},
  journal={IEEE Robotics and Automation Letters}, 
  title={TACT: Humanoid Whole-Body Contact Manipulation Through Deep Imitation Learning With Tactile Modality}, 
  year={2025},
  volume={10},
  number={8},
  pages={7819-7826},
  doi={10.1109/LRA.2025.3580329}}

@InProceedings{falcon2025,
  title = 	 {FALCON: Learning Force-Adaptive Humanoid Loco-Manipulation},
  author =       {Zhang, Yuanhang and Yuan, Yifu and Gurunath, Prajwal and Gupta, Ishita and Omidshafiei, Shayegan and Agha-mohammadi, Ali-akbar and Vazquez-Chanlatte, Marcell and Pedersen, Liam and He, Tairan and Shi, Guanya},
  booktitle = 	 {Proceedings of The 8th Annual Learning for Dynamics and Control Conference},
  pages = 	 {265--281},
  year = 	 {2026},
  editor = 	 {Sukhatme, Gaurav and Lindemann, Lars and Tu, Stephen and Wierman, Adam and Atanasov, Nikolay},
  volume = 	 {331},
  series = 	 {Proceedings of Machine Learning Research},
  month = 	 {17--19 Jun},
  publisher =    {PMLR},
  url = 	 {https://proceedings.mlr.press/v331/zhang26a.html}
}

@InProceedings{ze2025twist,
  title = 	 {TWIST: Teleoperated Whole-Body Imitation System},
  author =       {Ze, Yanjie and Chen, Zixuan and Araujo, Joao Pedro and Cao, Zi-ang and Peng, Xue Bin and Wu, Jiajun and Liu, Karen},
  booktitle = 	 {Proceedings of The 9th Conference on Robot Learning},
  pages = 	 {2143--2154},
  year = 	 {2025},
  editor = 	 {Lim, Joseph and Song, Shuran and Park, Hae-Won},
  volume = 	 {305},
  series = 	 {Proceedings of Machine Learning Research},
  month = 	 {27--30 Sep},
  publisher =    {PMLR},
  url = 	 {https://proceedings.mlr.press/v305/ze25a.html}
}

@misc{dawson2022barrierforce,
      title={Barrier functions enable safety-conscious force-feedback control}, 
      author={Charles Dawson and Austin Garrett and Falk Pollok and Yang Zhang and Chuchu Fan},
      year={2022},
      eprint={2209.12270},
      archivePrefix={arXiv},
      primaryClass={cs.RO},
      url={https://arxiv.org/abs/2209.12270}, 
}

@ARTICLE{wang2026guardingforce,
  author={Wang, Xinming and Yang, Jun and Mao, Jianliang and Li, Shihua and Yan, Yunda},
  journal={IEEE Robotics and Automation Letters}, 
  title={Guarding Force: Safety-Critical Compliant Control for Robot-Environment Interaction}, 
  year={2026},
  volume={11},
  number={1},
  pages={930-937},
  doi={10.1109/LRA.2025.3636028}}

@ARTICLE{forge2025,
  author={Noseworthy, Michael and Tang, Bingjie and Wen, Bowen and Handa, Ankur and Kessens, Chad and Roy, Nicholas and Fox, Dieter and Ramos, Fabio and Narang, Yashraj and Akinola, Iretiayo},
  journal={IEEE Robotics and Automation Letters}, 
  title={FORGE: Force-Guided Exploration for Robust Contact-Rich Manipulation Under Uncertainty}, 
  year={2025},
  volume={10},
  number={5},
  pages={4436-4443},
  doi={10.1109/LRA.2025.3551637}}

@ARTICLE{tacman2024,
  author={Zhao, Zihang and Li, Yuyang and Li, Wanlin and Qi, Zhenghao and Ruan, Lecheng and Zhu, Yixin and Althoefer, Kaspar},
  journal={IEEE Transactions on Robotics}, 
  title={Tac-Man: Tactile-Informed Prior-Free Manipulation of Articulated Objects}, 
  year={2025},
  volume={41},
  number={},
  pages={538-557},
  doi={10.1109/TRO.2024.3508134}}

@INPROCEEDINGS{doorbot2025,
  author={Wang, Zhi and Mo, Yuchen and Jin, Shengmiao and Yuan, Wenzhen},
  booktitle={2025 IEEE International Conference on Robotics and Automation (ICRA)}, 
  title={DoorBot: Closed-Loop Task Planning and Manipulation for Door Opening in the Wild with Haptic Feedback}, 
  year={2025},
  volume={},
  number={},
  pages={16058-16064},
  doi={10.1109/ICRA55743.2025.11128394}}

@ARTICLE{foar2025,
  author={He, Zihao and Fang, Hongjie and Chen, Jingjing and Fang, Hao-Shu and Lu, Cewu},
  journal={IEEE Robotics and Automation Letters}, 
  title={FoAR: Force-Aware Reactive Policy for Contact-Rich Robotic Manipulation}, 
  year={2025},
  volume={10},
  number={6},
  pages={5625-5632},
  doi={10.1109/LRA.2025.3560871}}

@INPROCEEDINGS{zhang2024dynamic,
  author={Zhang, Xiang and Tomizuka, Masayoshi and Li, Hui},
  booktitle={2024 IEEE International Conference on Robotics and Automation (ICRA)}, 
  title={Bridging the Sim-to-Real Gap with Dynamic Compliance Tuning for Industrial Insertion}, 
  year={2024},
  volume={},
  number={},
  pages={4356-4363},
  doi={10.1109/ICRA57147.2024.10610707}}

@misc{liang2024rma,
      title={Rapid Motor Adaptation for Robotic Manipulator Arms}, 
      author={Yichao Liang and Kevin Ellis and João Henriques},
      year={2024},
      eprint={2312.04670},
      archivePrefix={arXiv},
      primaryClass={cs.RO},
      url={https://arxiv.org/abs/2312.04670}, 
}

@InProceedings{zhang2023admittance,
  title = 	 {Efficient Sim-to-real Transfer of Contact-Rich Manipulation Skills with Online Admittance Residual Learning},
  author =       {Zhang, Xiang and Wang, Changhao and Sun, Lingfeng and Wu, Zheng and Zhu, Xinghao and Tomizuka, Masayoshi},
  booktitle = 	 {Proceedings of The 7th Conference on Robot Learning},
  pages = 	 {1621--1639},
  year = 	 {2023},
  editor = 	 {Tan, Jie and Toussaint, Marc and Darvish, Kourosh},
  volume = 	 {229},
  series = 	 {Proceedings of Machine Learning Research},
  month = 	 {06--09 Nov},
  publisher =    {PMLR},
  url = 	 {https://proceedings.mlr.press/v229/zhang23e.html}
}

@article{raibert1981hybrid,
    author = {Raibert, M. H. and Craig, J. J.},
    title = {Hybrid Position/Force Control of Manipulators},
    journal = {Journal of Dynamic Systems, Measurement, and Control},
    volume = {103},
    number = {2},
    pages = {126-133},
    year = {1981},
    month = {06},
    issn = {0022-0434},
    doi = {10.1115/1.3139652},
    url = {https://doi.org/10.1115/1.3139652},
    eprint = {https://asmedigitalcollection.asme.org/dynamicsystems/article-pdf/103/2/126/5777717/126_1.pdf},
}

@article{hogan1985impedance,
    author = {Hogan, Neville},
    title = {Impedance Control: An Approach to Manipulation: Part I—Theory},
    journal = {Journal of Dynamic Systems, Measurement, and Control},
    volume = {107},
    number = {1},
    pages = {1-7},
    year = {1985},
    month = {03},
    issn = {0022-0434},
    doi = {10.1115/1.3140702},
    url = {https://doi.org/10.1115/1.3140702},
    eprint = {https://asmedigitalcollection.asme.org/dynamicsystems/article-pdf/107/1/1/5492345/1_1.pdf},
}

@misc{weng2025hdmilearninginteractivehumanoid,
      title={HDMI: Learning Interactive Humanoid Whole-Body Control from Human Videos}, 
      author={Haoyang Weng and Yitang Li and Nikhil Sobanbabu and Zihan Wang and Zhengyi Luo and Tairan He and Deva Ramanan and Guanya Shi},
      year={2025},
      eprint={2509.16757},
      archivePrefix={arXiv},
      primaryClass={cs.RO},
      url={https://arxiv.org/abs/2509.16757}, 
}

@misc{liu2025forcemimicforcecentricimitationlearning,
      title={ForceMimic: Force-Centric Imitation Learning with Force-Motion Capture System for Contact-Rich Manipulation}, 
      author={Wenhai Liu and Junbo Wang and Yiming Wang and Weiming Wang and Cewu Lu},
      year={2025},
      eprint={2410.07554},
      archivePrefix={arXiv},
      primaryClass={cs.RO},
      url={https://arxiv.org/abs/2410.07554}, 
}

@INPROCEEDINGS{Luo-RSS-21, 
    AUTHOR    = {Jianlan Luo AND Oleg Sushkov AND Rugile Pevceviciute AND Wenzhao Lian AND Chang Su AND Mel Vecerik AND Ning Ye AND Stefan Schaal AND Jonathan Scholz}, 
    TITLE     = {{Robust Multi-Modal Policies for Industrial Assembly via Reinforcement Learning and Demonstrations: A Large-Scale Study}}, 
    BOOKTITLE = {Proceedings of Robotics: Science and Systems}, 
    YEAR      = {2021}, 
    ADDRESS   = {Virtual}, 
    MONTH     = {July}, 
    DOI       = {10.15607/RSS.2021.XVII.088} 
}

@inproceedings{anand2022evaluation,
  title={Evaluation of variable impedance-and hybrid force/motioncontrollers for learning force tracking skills},
  author={Anand, Akhil S and Myrestrand, Martin Hagen and Gravdahl, Jan Tommy},
  booktitle={2022 IEEE/SICE International Symposium on System Integration (SII)},
  pages={83--89},
  year={2022},
  organization={IEEE}
}

\end{document}